\documentclass[]{fairmeta}

\usepackage{pifont}
\usepackage{xspace}
\newcommand{\model}{\textsc{CRISP}\xspace}
\usepackage{multirow} 
\usepackage{makecell}
\usepackage[dvipsnames]{xcolor}
\usepackage[most]{tcolorbox}
\usepackage{dirtytalk}
\usepackage{amssymb}
\usepackage{amsfonts}
\usepackage{wrapfig}

\title{Generative Recommendation Is Not Language Processing:  Decoupling Item Sequences from Discrete Tokens in Generative Retrieval}

\author[1]{Wenhan Gao}
\author[1]{Jiarui Feng}
\author[1]{Alvin Chen}
\author[3]{Jian Luo}
\author[3]{Ruichen Xu}
\author[2]{Wenyu Wang}
\author[1]{Limei Wang}
\author[1]{Junjie Yang}
\author[1]{Dongqi Fu}
\author[1]{Chenglin Wei}
\author[1]{Tao Jia}
\author[2]{Ke Pan}
\author[2]{Li Yu}
\author[1]{Sri Reddy}
\author[2]{Jerry Fu}
\author[1]{Nipun Mathur}
\author[1]{Hong Li}
\author[1]{Lars Backstrom}
\affiliation[1]{Meta Recommendation System}
\affiliation[2]{Meta FB}
\affiliation[3]{Stony Brook University}

\abstract{ Generative retrieval (GR) quantizes items into discrete Semantic IDs (SIDs) and autoregressively decodes targets without nearest neighbor search. Echoing LLMs, prevailing GR frameworks flatten an $N$-item sequence into $N \times L$ tokens for $L$ SID layers, imposing quantization loss and additional computational costs ($\mathcal{O}(N^2L^2)$ for attention and $\mathcal{O}(NL)$ for linear layers). Although seminal GR literature implicitly assumes that user history must be tokenized into SIDs to predict SID targets, this input discretization is not necessary. Sequential embedding-based retrieval (Seq-EBR, e.g., SASRec, HSTU) can be trained generatively, but it neither discretizes items nor suffers from these issues. We present a core equivalence between GR and Sequential EBR, and based on this insight, we propose \underline{\textbf{C}}ontinuous \underline{\textbf{R}}epresentations with \underline{\textbf{I}}solated \underline{\textbf{S}}emantic-ID \underline{\textbf{P}}rediction (\model). \model aims to decouple item sequence modeling from discrete SID generation to leverage the strengths of both GR and Seq-EBR. To do this, \model introduces span-isolated attention, a hierarchical history pointer (HHP), and an SID output head such that inference only sees a compact item embedding sequence, retains ANN-free generative retrieval ability, and benefits from in-context learning like LLMs.  Experiments demonstrate that \model achieves SOTA performance, on average +33.8\% Recall@32 on RecIF-Bench alongside a $>4\times$ inference speedup and +9.6\% HR@10 on Amazon over OneRec.}

\date{\today}
\correspondence{Wenhan Gao at \email{wenhan2026@meta.com}}
\metadata[Keywords]{Recommender systems, Generative retrieval, Large language models}

\begin{document}
\maketitle

\section{Introduction}
In recent years, generative recommendation that frames recommendation as a sequence generation task has become a thriving research area~\citep{generative_retrieval_survey, LLM_retrieval_survey}. In this paradigm, models typically leverage a Transformer backbone~\citep{tiger_google_neurips2023, RLP_recsys2022, hstu_meta_icml2024} to predict the next item end-to-end conditioned on user history. Within this scope, two lines of research have diverged based on how target items are represented and retrieved. The first line, Sequential Embedding-Based Retrieval (Seq-EBR), such as HSTU~\citep{hstu_meta_icml2024} and SASRec~\citep{SASRec_icdm2018}, models user history as a sequence of dense item vectors, compressing user state into a latent embedding to retrieve items via Maximum Inner Product Search (MIPS). While computationally scalable along the sequence dimension, Seq-EBR relies heavily on external approximate nearest neighbor (ANN) indexes, suffers from index staleness, and depends on biased sampled-softmax or contrastive objectives during training due to the intractability of normalizing over trillion-item catalogs.

To bypass MIPS, Generative Retrieval (GR)~\citep{tiger_google_neurips2023, OpenOneRec, dsi_google_neurips2022} replaces continuous item embeddings with hierarchical discrete codes, often Semantic IDs (SIDs)\footnote{To avoid confusion, we refer to the complete item tuple as an SID, and each individual token as a code.}, typically constructed via Residual Quantized (RQ) K-means or VAEs~\citep{RQVAE_CVPR2022}. Acting as a learned index, the model autoregressively generates target SIDs conditioned on user history, avoiding ANN entirely. However, prevailing GR literature, such as TIGER~\citep{tiger_google_neurips2023}, OneRec~\citep{onerec}, LC-Rec~\citep{lc_rec}, and PLUM~\citep{PLUM_google}, mirrors LLMs by flattening user history into multi-token SIDs and training token by token. Even models without language modeling objectives cast recommendation as discrete sequence processing, likely because tokenizing historical items into SIDs seems natural when predicting SIDs. Consequently, for an interaction history of $N$ items with an SID depth of $L$, sequence length inflates to $N \times L$. This imposes excessive computational overheads of $\mathcal{O}(N^2L^2)$ for attention and $\mathcal{O}(NL)$ for linear layers in the transformer trunk. Furthermore, input discretization introduces an inherent dilemma: shallow codebooks suffer severe quantization loss, whereas deeper codebooks compound sequence inflation.

Overall, Seq-EBR and GR offer complementary strengths in generative recommendation. However, we show that Seq-EBR and GR are not fundamentally disjoint paradigms; rather, Seq-EBR represents a degenerate special case of generative retrieval where the codebook depth is $L = 1$ and the codebook size $K$ equals the catalog size ($K = \vert{}\mathcal{V}\vert{}$; $\mathcal{V}$ denotes the item catalog). Under this $L=1$ regime, the decoder projection head collapses into a single massive matrix $\mathbf{W} \in \mathbb{R}^{\vert{}\mathcal{V}\vert{} \times d}$, directly fulfilling the role of the external vector database in Seq-EBR, while the multi-token autoregressive objective simplifies to standard full-catalog cross-entropy. We elaborate on this connection in Sec.~\ref{sec:unified_view}. Because normalizing over millions or even billions of items is computationally intractable, Seq-EBR is forced to rely on approximate negative sampling during training and external MIPS/ANN indices during serving.

\begin{table*}[t]
\centering
\small
\caption{Comparison across sequential retrieval paradigms. \model achieves both ANN-free generative retrieval and sequence-length efficiency while preserving continuous dense vectors, exact cross-entropy supervision, and compatibility with preference optimization.}
\vspace{-10pt}
\label{tab:rec_zoo}
\resizebox{\textwidth}{!}{%
\begin{tabular}{lccc}
\toprule
\textbf{Property} & 
\makecell{Seq-EBR\\\textit{(HSTU / SASRec)}} & 
\makecell{Pure SID GR\\\textit{(TIGER / OneRec)}} & 
\makecell{\textbf{Decoupled SID GR}\\\textbf{(Our \model)}} \\
\midrule
Input Signal & Dense Vectors (lossless) & Quantized SIDs (lossy) & \textbf{Dense Vectors (lossless)} \\
History Sequence Length & $N$ (Compact) & $N \times L$ (Inflated) & $\mathbf{N}$ \textbf{(Compact)} \\
FLOPs\textsuperscript{*} & $\mathcal{O}(N^2)$ attention + $\mathcal{O}(N)$ linear & $\mathcal{O}((N \cdot L)^2)$ + $\mathcal{O}(N\cdot L)$  & $\mathbf{\mathcal{O}(N^2) + \mathcal{O}(N) }$ \\
Retrieval Mechanism & ANN Search & Generative (Model as Index) & \textbf{Generative (Model as Index)} \\
Supervision Loss & Sampled Softmax/InfoNCE (Biased) & Next-Token CE (Exact) & \textbf{Next-Token CE (Exact)} \\
Preference Optimization & Incompatible & Compatible & \textbf{Compatible} \\
\bottomrule
\multicolumn{4}{l}{\text{\footnotesize \textsuperscript{*} Linear layers (attention linear projections and FFNs) dominate FLOPs for short and medium sequence lengths (e.g., sequences up}}\\
\multicolumn{4}{l}{\text{\footnotesize \hspace{6pt} to a few thousand tokens) due to $O(d^2)$ with respect to model dimension $d$.}}
\end{tabular}
}
\vspace{-15pt}
\end{table*}

Building on this insight, we challenge the conventional coupling of sequence modeling with discrete tokens and propose \model (\underline{\textbf{D}}ecoupled \underline{\textbf{I}}tem \underline{\textbf{S}}equences with \underline{\textbf{C}}odebook \underline{\textbf{O}}utputs). \textbf{By modeling user histories as continuous length-$N$ sequences, \model preserves the representational fidelity and efficiency of Seq-EBR. To enable codebook outputs, we introduce three core components in addition to a standard Seq-EBR model: (1) a lightweight causal SID head factorizing $\vert{}\mathcal{V}\vert{}$-way classification into $L$ compact codebook decisions ($K \ll \vert{}\mathcal{V}\vert{}$) to enable ANN-free generative retrieval; (2) span-isolated attention to enforce sound causal inference across sequence boundaries; and (3) a hierarchical history pointer (HHP) for effective in-context learning directly from user history.} This architectural design directly enables exact cross-entropy supervision for next-item prediction, eliminating negative sampling and unlocking modern LLM preference optimization frameworks such as GRPO~\citep{minionerec}. Table~\ref{tab:rec_zoo} summarizes the trade-offs among Seq-EBR, GR, and \model. On the Amazon Reviews dataset~\citep{amazon_reviews_dataset_2014} and RecIF-Bench~\citep{OpenOneRec}, \model outperforms strong baselines, achieving an average +33.8\% gain in Recall@32 on RecIF-Bench and +9.6\% improvement in HR@10 on Amazon over OneRec~\citep{OpenOneRec}, and a $>4\times$ inference speedup.

Our contributions can be summarized as follows: \ding{172} We bridge Seq-EBR and GR under a unified conceptual perspective, arguing that existing GR models needlessly conflate item sequence modeling with discrete tokens; \ding{173} We propose \model, an architecture that unites the strengths of both paradigms, achieving ANN-free generative retrieval with sequence-length efficiency while preserving continuous item representations and exact cross-entropy supervision; and \ding{174} Comprehensive experiments demonstrate that \model achieves SOTA performance over strong GR baselines while delivering significant efficiency gains.

\section{Related Work}
\textbf{Deep Sequential Recommenders.} 
Deep sequential architectures have established a rich foundation in recommendation research. GRU4Rec~\citep{gru_rec} first introduces recurrent modeling to the field using gated recurrent units (GRUs). To better capture long-term user intent, NARM~\citep{NARM} and AttRec~\citep{AttRec} integrate attention mechanisms with GRUs. SASRec~\citep{SASRec_icdm2018} demonstrates that unidirectional self-attention, similar to decoder-only Transformers, effectively models sequential user interactions. Inspired by early language models, BERT4Rec~\citep{bert4rec} and Transformers4Rec~\citep{transformers4rec} apply bidirectional Transformer backbones with masking objectives to sequential recommendation. More recently, HSTU~\citep{hstu_meta_icml2024} scales causal sequential recommendation to industrial workloads by replacing the standard Transformer's softmax self-attention and FFNs with an efficient, pointwise-gated transduction block equipped with relative spatio-temporal bias. Despite architectural differences, these models still rely on MIPS-based ANN retrieval.

\textbf{Generative Retrieval and LLMs for Generative Retrieval.}
Generative retrieval (GR) originates in document search, where models autoregressively decode identifiers such as document titles, atomic IDs, or semantic IDs (SIDs)~\citep{GENRE, DSI, NCI}. Adapting this framework, TIGER~\citep{tiger_google_neurips2023} introduces generative item retrieval to recommender systems. GR recommenders represent items as discrete SIDs; for example, TIGER and LC-Rec~\citep{lc_rec} apply residual vector quantization (RQ-VAE) to textual embeddings derived from item titles and descriptions. Subsequent efforts, such as EAGER~\citep{eager}, further enrich item tokenization by jointly encoding semantic features and collaborative signals. Inspired by the rapid progress of large language models (LLMs), contemporary GR approaches increasingly adopt LLM-style backbones to exploit favorable scaling behaviors, integrate advanced training strategies such as preference optimization~\citep{minionerec}, or directly employ pre-trained LLMs, continually pre-training them to align SIDs with natural language representations~\citep{PLUM_google} and even leverage their inherent reasoning capabilities~\citep{rearec, onerec_think}. Notably, at industrial scale, generative retrieval models have started to replace heavy cascade systems of retrieval--ranking with an end to end model~\citep{OpenOneRec, mtgr, onepiece}.

\section{A Unified View on Seq-EBR and GR}\label{sec:unified_view}

In this section, we analyze the mathematical and functional relationship between Seq-EBR and GR. We show that Seq-EBR can be thought of as a degenerate, single-codebook-layer instance of GR ($L=1$).

\subsection*{Equivalence: Seq-EBR as Single-Step GR}\label{sec:equivalence_proof}

Let $\mathcal{S}_t = (x_1, x_2, \dots, x_t)$ denote an ordered item sequence up to time step $t$, where each item belongs to a discrete catalog $\mathcal{V}$. In Seq-EBR models such as SASRec~\citep{SASRec_icdm2018} and HSTU~\citep{hstu_meta_icml2024}, items are mapped into a latent space via an input embedding table $\mathbf{E}_{\text{in}} \in \mathbb{R}^{\vert{}\mathcal{V}\vert{} \times d}$; we ignore other features such as time and action encoding in this discussion since it is out of scope and these features can be applied to GR as well. The sequential backbone then processes these continuous embeddings to produce a continuous latent state $\mathbf{h}_t \in \mathbb{R}^d$, summarizing the user's historical interaction context. Candidate item scoring relies on an output embedding table $\mathbf{E}_{\text{out}} \in \mathbb{R}^{\vert{}\mathcal{V}\vert{} \times d}$, which could be the same as the input embedding table but is often different, representing the item catalog. The likelihood of retrieving target item $i \in \mathcal{V}$ is formulated as an energy-based categorical distribution over the entire catalog:
\begin{equation}
P(y = i \mid \mathcal{S}_t) = \frac{\exp\left(\langle \mathbf{h}_t, \mathbf{E}_{\text{out}, i} \rangle \right)}{\sum_{j \in \mathcal{V}} \exp\left(\langle \mathbf{h}_t, \mathbf{E}_{\text{out}, j} \rangle \right)},
\label{eq:seq_ebr_prob}
\end{equation}
where $ \mathbf{E}_{\text{out}, i} \in \mathbb{R}^d$ denotes the $i$-th row of $\mathbf{E}_{\text{out}}$. 

During training, the model minimizes the negative log-likelihood $\mathcal{L} = -\log P(y = i^* \mid \mathcal{S}_t)$. At inference time, identifying the most probable candidate corresponds to finding the items with maximum inner product.

In GR models (e.g., TIGER~\citep{tiger_google_neurips2023} and OneRec~\citep{onerec}), items are represented by a discrete code tuple of depth $L$, $(c_1, \dots, c_L)$, with codebook vocabulary size $K$. Let us consider the case when the code depth is set to a single step ($L = 1$) and vocabulary size is equal to the full catalog ($K = \vert{}\mathcal{V}\vert{}$). As the item sequence is a sequence of discrete tokens, GR models resonates LLMs a lot. There is an embedding layer $\mathbf{W}_{\text{embed}} \in \mathbb{R}^{K\times d}$ that embeds discrete tokens, routes them through a transformer backbone to yield a continuous latent hidden state $\mathbf{h}_t \in \mathbb{R}^d$, and projects $\mathbf{h}_t$ via an LM head $\mathbf{W}_{\text{head}} \in \mathbb{R}^{K \times d}$ into logits: 
\begin{equation}
    \text{Logits}_t = LM(\mathbf{h}_t) = \mathbf{h}_t \mathbf{W}_{\text{head}} ^\top \in \mathbb{R}^{1 \times K}.
\end{equation}
Similarly, the categorical distribution of the next token is:
\begin{equation}
\begin{aligned}
P(y = i \mid \mathcal{S}_t) &= \frac{\exp\left(\text{Logits}_{t, i}\right)}{\sum_{j \in \mathcal{V}}\exp\left(\text{Logits}_{t, j}\right)} \\
&= \frac{\exp\left(\langle \mathbf{h}_t, \mathbf{W}_{\text{head}, i} \rangle\right)}{\sum_{j \in \mathcal{V}} \exp\left(\langle \mathbf{h}_t, \mathbf{W}_{\text{head}, j} \rangle\right)}. 
\end{aligned}
\end{equation}
During training, GR/LLM models also minimize the negative log likelihood. At inference time, the most probable token is the item with the maximum logit (inner product).  

Conceptually, one can find that this $L = 1, K = \vert{}\mathcal{V}\vert{}$ GR is equivalent to Seq-EBR if we view the LLM embedding layer $\mathbf{W}_{\text{embed}}$ as the input embedding table $\mathbf{E}_{\text{in}}$ in Seq-EBR and the LM head projection $\mathbf{W}_{\text{head}}$ as the output embedding table $\mathbf{E}_{\text{out}}$ given that the training and inference objectives are the same. Hence, Seq-EBR is not an orthogonal paradigm to GR; rather, they are mathematically and functionally deeply connected. 

\begin{figure*}[t]
    \centering
    \includegraphics[width=\textwidth]{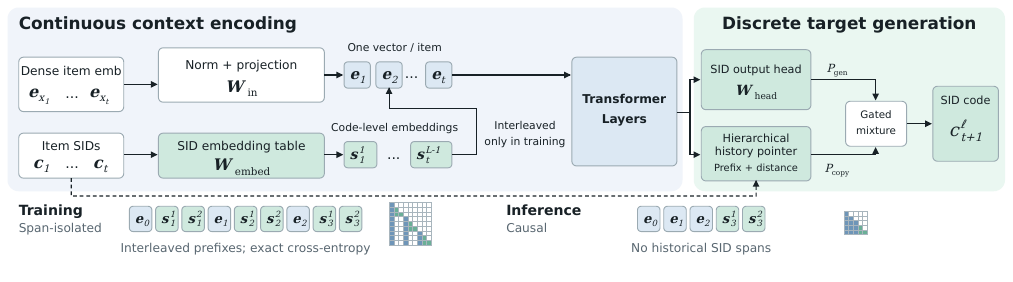}
    \vspace{-35pt}
    \caption{
       Overview of \model, decoupling continuous history encoding from hierarchical SID generation. Each historical item contributes one projected dense vector. SID-prefix embeddings are interleaved during training for parallel next-item supervision under span-isolated attention; inference retains only the compact item history and current target prefix. Transformer states drive a compact SID output head and a hierarchical history pointer, whose probabilities are combined through a learned gate to predict the next SID code. 
    }
    \label{fig:crisp-architecture}
\end{figure*}

\section{\model: Decoupled Item Sequences with Codebook Outputs}\label{sec:method}

In this section, we first point to the vocabulary explosion problem in Seq-EBR in Sec.~\ref{subsec:curse_of_vocab}. Then, we transition to how to resolve this problem with a multi-layer codebook and give the motivation and an overview of our proposed \model in Sec.~\ref{subsec:crisp_overview}. Finally, we present the architectural details of \model in Sec.~\ref{subsec:crisp_arch}. An overview of the architecture is provided in Fig.~\ref{fig:crisp-architecture}.

\subsection{The Curse of Vocabulary Size}\label{subsec:curse_of_vocab}

Given the formulation established in Sec.~\ref{sec:unified_view}, a fundamental question arises: \textit{Why are Seq-EBR models not considered generative retrieval even though they fundamentally model the exact same categorical distribution as GR/LLM models? In theory, a standard Seq-EBR model could be supervised via the exact same cross-entropy loss and produce samples from the categorical distribution directly to do generative retrieval.} However, in real recommendation funnels, the item catalog often consists of millions of items or even billions of items~\citep{recsys_survey, hstu_meta_icml2024,recsys_items}. Unfortunately, computing the normalization partition function $Z = \sum_{j \in \mathcal{V}} \exp(\langle \mathbf{h}_t, \mathbf{E}_{\text{out}, j}\rangle )$ over millions of items at each training step is computationally intractable; therefore, Seq-EBR must resort to sampled-softmax approximations or InfoNCE contrastive losses. At serving time, exact argmax evaluation is impossible as it also requires calculating inner products over the entire catalog; therefore, algorithms like ANN are applied. 

\begin{tcolorbox}[before skip=0.2cm, after skip=0.2cm, boxsep=0.0cm, middle=0.1cm, top=0.1cm, bottom=0.1cm]
\textit{\textbf{(Key Insight)} In the literature, GR is contrasted with Seq-EBR by saying \say{we don't use vector databases or MIPS/ANN}. We frame it directly by saying \say{Seq-EBR is GR but because the vocabulary, i.e. the item catalog, is too large, it is forced to use MIPS/ANN and negative sampling as a computational relief.}}
\end{tcolorbox}

\subsection{\model: Reducing Vocabulary Size with Compact Dense Item Sequences}\label{subsec:crisp_overview}

GR resolves the vocabulary explosion by factorizing the catalog into $L$ hierarchical decisions over compact codebooks ($K_l \ll \vert{}\mathcal{V}\vert{}$) via Residual Quantization~\citep{tiger_google_neurips2023, onerec}. Normalizing over $K_l$ candidates at each decoding step enables closed-form cross-entropy during training and ANN-free retrieval at inference. However, prevailing GR frameworks enforce an unnecessary representation symmetry between input context and target generation. Flattening an interaction history of $N$ items into $N \times L$ discrete Semantic IDs (SIDs) introduces severe quantization loss and inflates sequence length, imposing an $\mathcal{O}((N \cdot L)^2)$ attention and $\mathcal{O}(N \cdot L)$ linear compute burden on the backbone. 

Importantly, context modeling and target prediction serve fundamentally different mathematical roles. Observed historical interactions are deterministic events free from normalization/vocab size bottlenecks; they are best modeled as continuous, compact embeddings ($L_{\text{in}} = 1$) to maximize throughput and preserve fine-grained semantics. Conversely, candidate retrieval requires selecting from millions of unobserved items, where discrete hierarchical factorization ($L_{\text{out}} = L > 1$) is necessary to eliminate ANN search and full-catalog partition functions.

\subsection{\model: Architecture}\label{subsec:crisp_arch}

In this subsection, we present the details of the \model architecture. Specifically, \model is a realization of  $L_{\text{in}} = 1$ for context encoding and $L_{\text{out}} = L > 1$ for target retrieval, combining the sequence-length efficiency of Seq-EBR with the generative precision of GR. Span-isolated attention is introduced to enable generative/sequential training and a hierarchical history pointer is introduced to augment the ability to perform in-context learning and copying of SID codes like LLM-style GRs.

\textbf{Setup.} Let $\mathcal{S}_t=(x_1,\dots,x_t)$ denote a user's interaction history of items, with $x_i\in\mathcal{V}$, where $\mathcal{V}$ is the catalog of all items. Each $x_i$ is associated with a hierarchical SID $\mathbf{c}_i=(c_i^1,\dots,c_i^L),\qquad c_i^\ell\in\{0,\dots,K_\ell-1\}$, where $L$ is the codebook depth and $K_\ell$ is the vocabulary size at level $\ell$, and let $\mathbf{C}^{\ell}\in\mathbb{R}^{K_\ell\times d_{\text{c}}}$ denote the frozen codebook at level $\ell$ obtained from pretrained embeddings $\mathbf{e}_\text{c} \in \mathbb{R}^{d_{\text{c}}}$. Given $\mathcal{S}_t$, our goal is to generate the SID of a target item. The central design principle of \model is to decouple the representation of observed historical items from the discrete factorization used to generate unobserved targets. Note that technically, the input item embeddings can be derived from pretrained vectors (e.g., semantic embeddings) or a learned hash embedding table; furthermore, the SIDs are obtained from pretrained item embeddings, which are not necessarily the same as the input embeddings.

\subsubsection*{\model: Span-isolated Attention, SID Prediction, and Hierarchical History Pointer}

Each item $x_i$ is represented by a single item embedding $\mathbf{e}_{x_i}\in\mathbb{R}^{d_{\text{in}}}$. The item representation is
\begin{equation}
\mathbf{e}_{i} =\mathbf{W}_{\mathrm{in}}\operatorname{Norm}(\mathbf{e}_{x_i}),
\qquad \mathbf{W}_{\mathrm{in}}\in\mathbb{R}^{d\times d_\text{in}},
\label{eq:crisp_item_vector}
\end{equation}
where $\mathbf{W}_{\mathrm{in}}$ is a learnable projection layer mapping item embeddings to the model dimension $d$. Target retrieval uses discrete codes $\mathbf{c}_i =(c_i^1,\dots,c_i^L)$ that are mapped to continuous vectors of model dimension $d$ through learned, level-specific token embedding tables:
\begin{equation}
\mathbf{s}_i^\ell=\mathbf{W}_{\mathrm{embed}}^\ell[c_i^\ell],
\qquad \mathbf{W}_{\mathrm{embed}}^\ell\in\mathbb{R}^{K_\ell\times d}.
\label{eq:crisp_sid_embedding}
\end{equation}
These token embeddings are distinct from the frozen codebooks $\mathbf{C}^{\ell}$ used to construct SIDs. Now the training sequence is formed as 
\begin{equation}
\begin{split}
\mathbf{X} = \operatorname{Stack}\Bigl(
  & \mathbf{e}_0, \mathbf{s}_1^1, \dots, \mathbf{s}_1^{L-1}, 
    \mathbf{e}_1, \mathbf{s}_2^1, \dots, \mathbf{s}_2^{L-1}, \\
  & \dots, \mathbf{e}_{t-1}, \mathbf{s}_t^1, \dots, \mathbf{s}_t^{L-1}
\Bigr) \in \mathbb{R}^{tL \times d},
\end{split}
\label{eq:crisp_training_sequence}
\end{equation}
where $\mathbf{e}_0$ is a learned start-token ($\langle\texttt{bos}\rangle$ token) embedding and $\operatorname{Stack}$ places each vector in a row. The state at $\mathbf{e}_{i-1}$ predicts $c_i^1$, and the state at $\mathbf{s}_i^\ell$ predicts $c_i^{\ell+1}$. Thus, all $L$ codes are supervised, but only the first $L-1$ codes are supplied as teacher-forced inputs. This sequence can be processed by various sequential architectures (e.g., standard autoregressive Transformers or HSTU layers), where the primary difference of \model lies in how the attention mask is constructed. For illustration, we adopt the standard Transformer formulation below:
\begin{equation}
\begin{aligned}
\mathbf{Q}, \mathbf{K}, \mathbf{V} &= \operatorname{Norm}(\mathbf{X})\mathbf{W}^{\{Q, K, V\}}, \\
\mathbf{H} &\leftarrow \mathbf{X} + \left( \operatorname{softmax}\!\left(\frac{\mathbf{Q}\mathbf{K}^\top}{\sqrt{d}}\right) \odot \mathbf{M} \right)\mathbf{V}\mathbf{W}^{O}, \\
\mathbf{X} &\leftarrow \mathbf{H} + \operatorname{FFN}\!\left(\operatorname{Norm}(\mathbf{H})\right),
\end{aligned}
\label{eq:crisp_transformer}
\end{equation}
where $\mathbf{W}^Q, \mathbf{W}^K, \mathbf{W}^V, \mathbf{W}^O \in \mathbb{R}^{d \times d}$ denote learnable projection matrices, $\mathbf{M} \in \{0, 1\}^{tL \times tL}$ is the attention mask, and $\operatorname{FFN}(\cdot)$ is a position-wise feed-forward network. This process is repeated for a number of transformer blocks.

\begin{figure*}[t]
    \centering
    \includegraphics[width=\textwidth]{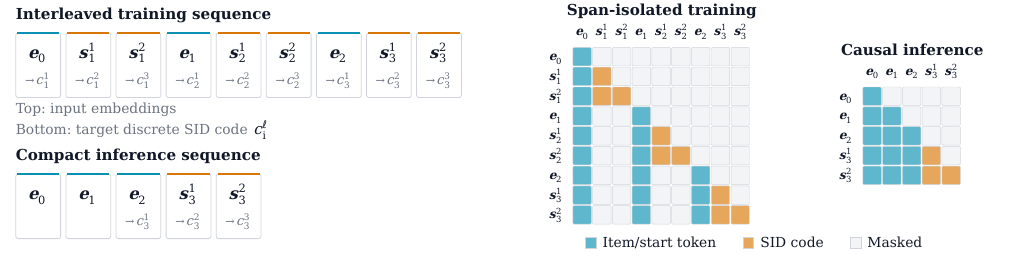}
    \vspace{-15pt}
    \caption{
        Training/inference sequence and attention in \model, illustrated with SID depth
        $L=3$. Training interleaves item embeddings $\mathbf{e}_i$
        and SID code embeddings $\mathbf{s}_i^\ell$.
        Span-isolated attention allows each target to attend only
        to historical item states and its own SID prefix.
        At inference, historical SID spans are omitted, and ordinary
        causal attention suffices over the compact item history
        and the current target's SID prefix.
        The discrete codes $c_i^\ell$ provide supervision during
        training and are generated autoregressively at inference.
    }\label{fig:crisp_seq_atten}
\end{figure*}

\textbf{Span-isolated Attention.} A conventional causal mask would allow later positions to attend to earlier SID-token states. To preserve the decoupling, we restrict each SID-token state to its own target's decoding span. Formally, let $\mathcal{S}_i$ denote the SID \textit{span} of the $i$-th item $(\mathbf{s}_i^1, \dots, \mathbf{s}_i^{L-1})$, and let $\mathcal{E}$ denote the item and start positions $ (\mathbf{e}_0, \ldots,  \mathbf{e}_t)$. The attention mask $\mathbf{M} \in \{0, 1\}^{tL \times tL}$ is defined entry-wise as:
\begin{equation}
M_{pq} =
\begin{cases}
1, & q \le p \ \text{and}\ 
\left[q \in \mathcal{E} \ \text{or}\ 
\exists i:\ p, q \in \mathcal{S}_i\right], \\
0, & \text{otherwise}.
\end{cases}
\label{eq:crisp_attention_mask}
\end{equation}
\textbf{Consequently, an item position $\mathbf{e}_i$ attends only to preceding item positions and itself, whereas a SID-token position additionally attends to its own causal SID prefix. In particular, item positions cannot attend to any historical SID span.} Applied at every layer, this mask ensures that historical information is carried exclusively through continuous item states. Historical SID tokens are therefore needed only for parallel next-item supervision during training and can be omitted at inference. The model encodes a length-$t$ item history instead of a length-$tL$ flattened SID history, reducing history-prefill computation and KV-cache storage while retaining autoregressive SID generation for the target item. An illustration of attention and sequence patterns is presented in Fig.~\ref{fig:crisp_seq_atten}.

\textbf{Positional Encoding.}
To avoid train-inference mismatch from omitting historical SID tokens at test time, we assign index $i$ to item vector $\mathbf{e}_i$ and $i+\ell-1$ to SID-token embedding $\mathbf{s}_i^\ell$. This aligns item and decoding positions across both stages. Inference-compatible temporal encodings (e.g., in HSTU) can be used alternatively.

\textbf{SID Prediction and Supervision.}
Let $\mathbf{h}_{i,\ell}\in\mathbb{R}^{d}$ denote the final Transformer state used to predict $c_i^\ell$, which is the state at $\mathbf{e}_{i-1}$ for $\ell=1$ or at $\mathbf{s}_i^{\ell-1}$ otherwise. A shared output projection followed by softmax produces the probabilities:
\begin{equation}
\begin{aligned}
\mathbf{z}_{i,\ell} &= \mathbf{W}_{\mathrm{head}}\operatorname{Norm}(\mathbf{h}_{i,\ell}), \\
\mathbf{p}_{i,\ell} &= \operatorname{softmax}(\mathbf{z}_{i,\ell}),
\end{aligned}
\label{eq:crisp_output_head}
\end{equation}
where $\mathbf{W}_{\mathrm{head}} \in \mathbb{R}^{|\mathcal{U}|\times d}$ is the prediction head, and $\mathcal{U}$ is the compact output vocabulary of all SIDs of different levels. Let $P_\theta(c_i^\ell\mid\mathcal{S}_{i-1},c_i^{<\ell})$ denote the probability assigned to the target code by $\mathbf{p}_{i,\ell}$. The next-item SID likelihood factorizes autoregressively:
\begin{equation}
P_\theta(\mathbf{c}_i\mid\mathcal{S}_{i-1})
=\prod_{\ell=1}^{L}
P_\theta(c_i^\ell\mid\mathcal{S}_{i-1},c_i^{<\ell}).
\label{eq:crisp_sid_likelihood}
\end{equation}
We train the generator by minimizing the log likelihood
\begin{equation}\label{eq:crisp_generator_loss}
\begin{aligned}
\mathcal{L}_{\mathrm{gen}}
&=-\frac{1}{tL}\sum_{i=1}^{t}\sum_{\ell=1}^{L}
\log P_\theta(c_i^\ell\mid\mathcal{S}_{i-1},c_i^{<\ell})
\\
&=\frac{1}{tL}\sum_{i=1}^{t}\sum_{\ell=1}^{L}
\operatorname{CE}\!\left(
\operatorname{softmax}(\mathbf{z}_{i,\ell}),\,c_i^\ell
\right).
\end{aligned}
\end{equation}
The softmax normalizes over the full compact output vocabulary, enabling exact cross-entropy supervision without catalog-level negative sampling. \textit{The model can be trained solely with this generation loss, or jointly with a standard Seq-EBR loss on embeddings as well for denser supervision and regularization.}

\textbf{Hierarchical History Pointer (HHP).}
 As SID codes represent semantic item clusters, the user sequence is likely to contain repeated codes (e.g., the user might engage in many basketball videos, and these videos all fall under the same first SID code). For pure SID GR, attention can find those tokens and reproduce them, which is ordinary in-context copying/learning. In \model, each history item is a continuous embedding. So turning one input vector back into its exact SID code is something for the trunk to learn and wastes important learning capabilities. We introduce a lightweight (1M parameters for a 1.7B model, $<$ 0.1\% of total FLOPs) component called \textit{Hierarchical History Pointer} to augment SID generation with a copy distribution over historical items (similar to in-context copying/learning of GR/LLMs). At decoding level $\ell$, eligible items share the current target SID prefix (e.g. at level 1, there is no restriction; at level 2, only items with the same level 1 are eligible):
\begin{equation}
\mathcal{H}_{i,\ell}
=\{j<i:c_j^{<\ell}=c_i^{<\ell}\}.
\end{equation}
Let $\bar{\mathbf{h}}_{i,\ell}
=\operatorname{Norm}(\mathbf{h}_{i,\ell})$. Learned projections of
the decoding state and input item vectors define pointer scores:
\begin{equation}
\begin{aligned}
\mathbf{q}_{i,\ell}
&=\mathbf{W}_{\mathrm{HHP}}^Q\bar{\mathbf{h}}_{i,\ell},
\qquad
\mathbf{k}_j=\mathbf{W}_{\mathrm{HHP}}^K\mathbf{e}_j,\\
r_{i,\ell,j}
&=\frac{\mathbf{q}_{i,\ell}^{\top}\mathbf{k}_j}
{\sqrt{d_{\mathrm{HHP}}}}+b_{\mathrm{rec}}(i-j),
\end{aligned}
\end{equation}
where $d_{\mathrm{HHP}}$ is the pointer dimension and
$b_{\mathrm{rec}}$ is a learned scalar bias per distance $(i-j)$ to inform the model how far two items are in the sequence.
We normalize only over eligible items:
\begin{equation}
\alpha_{i,\ell,j}=
\begin{cases}
\displaystyle
\frac{\exp(r_{i,\ell,j})}
{\sum_{k\in\mathcal{H}_{i,\ell}}\exp(r_{i,\ell,k})},
& j\in\mathcal{H}_{i,\ell},\\
0, & \text{otherwise}.
\end{cases}
\end{equation}
The pointer weights are aggregated by code and mixed with generation:
\begin{equation}
\begin{aligned}
P_{\mathrm{HHP}}(c)
&=\sum_{j\in\mathcal{H}_{i,\ell}}
\alpha_{i,\ell,j}\,\mathbb{I}[c_j^\ell=c],\\
g_{i,\ell}
&=\mathbb{I}[\mathcal{H}_{i,\ell}\ne\varnothing]\,
\sigma\!\left((\mathbf{w}_g^\ell)^\top
\bar{\mathbf{h}}_{i,\ell}+b_g^\ell\right),\\
P_\theta(c\mid\mathcal{S}_{i-1},c_i^{<\ell})
&=(1-g_{i,\ell})P_{\mathrm{gen}}(c)
+g_{i,\ell}P_{\mathrm{HHP}}(c).
\end{aligned}
\end{equation}
Training uses teacher-forced prefixes and minimizes Eq.~\eqref{eq:crisp_generator_loss} with the mixture probabilities. At inference, historical SID tuples are retained as HHP-memory metadata; their SID-token spans remain absent from the Transformer input.

\section{Experiments}

\textbf{Datasets. } We validate model performance on both a large-scale industrial dataset and standard academic benchmarks. First, we assess \model on RecIF-Bench~\cite{OpenOneRec}, an open-source anonymized industrial benchmark with approximately \textit{120M} interactions across \textit{200K} users over three domains: \textit{Short Video} (impressions with multi-faceted feedback such as likes, follows, comments, and effective views), \textit{Ad} (click sequences), and \textit{Product} (click sequences). SIDs and multimodal representations (text and visual embeddings) are provided for items in the dataset. Moreover, this dataset also provides textual content for LLM-native recommendation, including SID--caption alignment, user-persona grounding, and recommendation reasoning, etc. Because it is large in scale and provides more complete information for a modern generative recommender, RecIF-Bench serves as our main benchmark. We also evaluate \model on three subsets, \textit{Sports}, \textit{Beauty}, and \textit{Toys}, from the Amazon Product Reviews dataset~\citep{amazon_reviews_dataset_2014}, following TIGER~\citep{tiger_google_neurips2023} and GRLM~\citep{GRLM}.

\textbf{Baselines. } We evaluate \model against \ding{172} discriminative (ANN-based) Seq-EBR models, including SASRec~\citep{SASRec_icdm2018}, BERT4Rec~\citep{bert4rec}, GRU4Rec~\citep{gru_rec}, and HSTU~\citep{hstu_meta_icml2024}; \ding{173} GR models, including ReaRec~\citep{rearec}, TIGER~\citep{tiger_google_neurips2023}, LC-Rec~\citep{lc_rec}, and OneRec~\citep{OpenOneRec}, which incorporates GRLM~\citep{GRLM} already. 

\textbf{Evaluation metrics. } For RecIF-Bench, following OneRec, we use \textbf{Pass@1, Pass@32, and Recall@32} to evaluate the recommendation tasks and \textbf{AUC} to evaluate the \textit{Label Prediction} task. For Amazon datasets, following prior works~\citep{tiger_google_neurips2023, GRLM, OpenOneRec},  we use top-k Recall (\textbf{Recall@K}) and Normalized Discounted Cumulative Gain (\textbf{NDCG@K}) with K = 5, 10 to evaluate the recommendation performance.

\textbf{Implementation details.} To ensure a controlled comparison with our primary baseline, OneRec, we follow its setup on RecIF-Bench by adopting its exact backbone (Qwen3~\citep{qwen3technicalreport}), preserving normalization, attention, positional encoding, and feed-forward layers, along with the same item embeddings and 3-layer RQ-Kmeans SIDs provided in their dataset. For the Amazon benchmarks, where embeddings and SIDs are not provided, we generate item embeddings using Qwen3-Embedding-4B~\citep{qwen3embedding} and construct SIDs via RQ-Kmeans. We adapt the same Qwen3 backbone for \model by incorporating projected dense item inputs, SID prediction head, span-isolated attention with span-aware positional indices, and a hierarchical history pointer for historical SID prediction. We initialize \model from OneRec's released pretraining checkpoint to leverage its item-text alignment and reasoning foundation (there is no task-specific SFT, RL, or reasoning distillation). Because the smaller Amazon datasets risk overfitting with a full Qwen backbone without language co-training, we instead use a small transformer and train with both SID supervision and standard Seq-EBR supervision. Further details on training recipes and hyperparameters are provided in Appendix~\ref{app:train_detail}.

\begin{table*}[h!]
\centering
\caption{Results on RecIF-Bench. Baseline results are taken directly from OpenOneRec~\citep{OpenOneRec}. Our results are reported as $\text{mean}_{\pm\text{std}}$ across 3 random seeds. \textbf{Bold} indicates the best performance, and \underline{underline} indicates the second best across all evaluated methods. \textit{Improve (1.7B)} denotes the relative percentage improvement over OneRec-1.7B.}
\label{tab:recif_main_results}
\resizebox{\textwidth}{!}{%
\begin{tabular}{l|ccc|ccc|ccc|ccc|c}
\hline
\multirow{2}{*}{\textbf{Method}} &
\multicolumn{3}{c|}{\textbf{Short Video Rec}} &
\multicolumn{3}{c|}{\textbf{Ad Rec}} &
\multicolumn{3}{c|}{\textbf{Product Rec}} &
\multicolumn{3}{c|}{\textbf{Label-Cond. Rec}} &
\multicolumn{1}{c}{\textbf{Label Pred.}} \\
& Pass@1 & Pass@32 & Recall@32 & Pass@1 & Pass@32 & Recall@32 & Pass@1 & Pass@32 & Recall@32 & Pass@1 & Pass@32 & Recall@32 & AUC \\
\hline
SASRec          & 0.0045 & 0.1003 & 0.0119 & 0.0044 & 0.0980 & 0.0293 & 0.0052 & 0.0914 & 0.0175 & 0.0026 & 0.0380 & 0.0140 & 0.6244 \\
BERT4Rec        & 0.0040 & 0.0951 & 0.0113 & 0.0061 & 0.1225 & 0.0381 & 0.0054 & 0.0936 & 0.0193 & 0.0026 & 0.0372 & 0.0135 & 0.6598 \\
GRU4Rec         & 0.0051 & 0.0993 & 0.0117 & 0.0059 & 0.1102 & 0.0336 & 0.0047 & 0.0821 & 0.0161 & 0.0032 & 0.0393 & 0.0143 & 0.6640 \\
HSTU            & 0.0043 & 0.1010 & 0.0119 & 0.0076 & 0.1266 & 0.0409 & 0.0055 & 0.0914 & 0.0178 & 0.0026 & 0.0383 & 0.0139 & 0.6581 \\
ReaRec          & 0.0052 & 0.1002 & 0.0120 & 0.0035 & 0.1054 & 0.0327 & 0.0030 & 0.0907 & 0.0189 & 0.0027 & 0.0381 & 0.0137 & 0.6204 \\
TIGER           & 0.0168 & 0.1061 & 0.0132 & 0.0125 & 0.1769 & 0.0581 & 0.0120 & 0.1276 & 0.0283 & 0.0044 & 0.0337 & 0.0123 & \underline{0.6675} \\
LC-Rec          & 0.0341 & 0.1306 & 0.0180 & \underline{0.0197} & \underline{0.2096} & \underline{0.0723} & \textbf{0.0178} & \underline{0.1809} & \underline{0.0416} & \underline{0.0079} & 0.0420 & 0.0170 & 0.6139 \\
OneRec-1.7B     & \underline{0.0496} & \underline{0.1710} & \underline{0.0272} & 0.0169 & 0.2037 & 0.0707 & 0.0144 & 0.1571 & 0.0360 & 0.0064 & \underline{0.0431} & \underline{0.0184} & 0.6184 \\
\multirow{2}{*}{\textbf{\model-1.7B (Ours)}}
  & \textbf{0.0531} & \textbf{0.2250} & \textbf{0.0364} & \textbf{0.0203} & \textbf{0.2401} & \textbf{0.0841} & \textbf{0.0177} & \textbf{0.1843} & \textbf{0.0432} & \textbf{0.0119} & \textbf{0.0689} & \textbf{0.0299} & \textbf{0.7194} \\
  & {\scriptsize $\pm0.0015$} & {\scriptsize $\pm0.0088$} & {\scriptsize $\pm0.0015$} & {\scriptsize $\pm0.0006$} & {\scriptsize $\pm0.0014$} & {\scriptsize $\pm0.0008$} & {\scriptsize $\pm0.0012$} & {\scriptsize $\pm0.0023$} & {\scriptsize $\pm0.0011$} & {\scriptsize $\pm0.0002$} & {\scriptsize $\pm0.0024$} & {\scriptsize $\pm0.0012$} & {\scriptsize $\pm0.0011$} \\
\hline
\textit{Improve (1.7B)} & \textbf{+7.06\%} & \textbf{+31.58\%} & \textbf{+33.82\%} & \textbf{+20.12\%} & \textbf{+17.87\%} & \textbf{+18.95\%} & \textbf{+22.92\%} & \textbf{+17.31\%} & \textbf{+20.00\%} & \textbf{+85.94\%} & \textbf{+59.86\%} & \textbf{+62.50\%} & \textbf{+16.33\%} \\
\hline 
\end{tabular}%
}

\end{table*}

\subsection{Main Recommendation Domain Results}

\textbf{Results on RecIF-Bench. }
We report on 5 relevant RecIF-Bench tasks in Table~\ref{tab:recif_main_results}. Similarly, our proposed \model consistently achieves the best performance. Importantly, \model achieves an average improvement of 33.8\% in Recall@32 over OneRec even with a much smaller training budget: For task-specific SFT and RL after pretraining, OneRec still co-trains with a massive amount of general and recommendation reasoning data, whereas our model is trained only on recommendation user interaction data.

\textbf{Results on Amazon Datasets.} Table~\ref{tab:amazon_main_results} shows that our proposed \model consistently achieves the best performance on all 3 Amazon datasets. Notably, on average \model achieves an improvement of 9.6\% in Recall@10 compared to the previous SOTA OneRec, already a strong baseline that outperforms all other models by far.

\begin{table*}[h]
\centering
\caption{Results on three Amazon Product Reviews datasets. Baseline results are taken directly from OpenOneRec~\citep{OpenOneRec}. Our results are averaged over 3 random seeds with the mean$_{\pm\text{std}}$ reported. \textbf{Bold} indicates the best performance, and \underline{underline} indicates the second best. \model consistently achieves SOTA performance across all three datasets and metrics. Notably, it outperforms OneRec on all 12 metrics; OneRec is a strong baseline that leverages comprehensive collaborative filtering signals and adaptive strategies to utilize the LLM pretrained backbone with semantic understanding and world knowledge.}
\label{tab:amazon_main_results}
\resizebox{\textwidth}{!}{%
\begin{tabular}{l|cccc|cccc|cccc}
\hline
\multirow{2}{*}{\textbf{Method}} & \multicolumn{4}{c|}{\textbf{Beauty}} & \multicolumn{4}{c|}{\textbf{Sports}} & \multicolumn{4}{c}{\textbf{Toys}} \\
 & R@5 & R@10 & N@5 & N@10 & R@5 & R@10 & N@5 & N@10 & R@5 & R@10 & N@5 & N@10 \\ \hline
SASRec        & 0.0393 & 0.0639 & 0.0209 & 0.0289 & 0.0240 & 0.0389 & 0.0130 & 0.0178 & 0.0420 & 0.0658 & 0.0217 & 0.0294 \\
BERT4Rec      & 0.0219 & 0.0419 & 0.0120 & 0.0185 & 0.0151 & 0.0261 & 0.0083 & 0.0119 & 0.0200 & 0.0362 & 0.0102 & 0.0154 \\
GRU4Rec       & 0.0322 & 0.0539 & 0.0201 & 0.0271 & 0.0174 & 0.0278 & 0.0110 & 0.0144 & 0.0266 & 0.0453 & 0.0171 & 0.0231 \\
HSTU          & 0.0456 & 0.0643 & 0.0308 & 0.0368 & 0.0227 & 0.0347 & 0.0151 & 0.0190 & 0.0489 & 0.0649 & 0.0339 & 0.0391 \\
ReaRec        & 0.0488 & 0.0702 & 0.0341 & 0.0409 & 0.0231 & 0.0348 & 0.0152 & 0.0189 & 0.0517 & 0.0706 & 0.0369 & 0.0430 \\
TIGER         & 0.0413 & 0.0628 & 0.0277 & 0.0346 & 0.0216 & 0.0331 & 0.0145 & 0.0182 & 0.0367 & 0.0527 & 0.0255 & 0.0307 \\
LC-Rec        & 0.0495 & 0.0764 & 0.0338 & 0.0424 & 0.0269 & 0.0418 & 0.0177 & 0.0225 & 0.0350 & 0.0549 & 0.0221 & 0.0285 \\ 
OneRec        & \underline{0.0646} & \underline{0.0924} & \underline{0.0456} & \underline{0.0545} & \underline{0.0365} & \underline{0.0547} & \underline{0.0252} & \underline{0.0310} & \underline{0.0693} & \underline{0.0953} & \underline{0.0496} & \underline{0.0579} \\ 
\multirow{2}{*}{\textbf{\model (Ours)}} 
              & \textbf{0.0677} & \textbf{0.1000} & \textbf{0.0471} & \textbf{0.0575} & \textbf{0.0400} & \textbf{0.0601} & \textbf{0.0273} & \textbf{0.0337} & \textbf{0.0753} & \textbf{0.1057} & \textbf{0.0532} & \textbf{0.0630} \\
              & {\scriptsize $\pm0.0027$} & {\scriptsize $\pm0.0014$} & {\scriptsize $\pm0.0015$} & {\scriptsize $\pm0.0011$} & {\scriptsize $\pm0.0011$} & {\scriptsize $\pm0.0012$} & {\scriptsize $\pm0.0006$} & {\scriptsize $\pm0.0004$} & {\scriptsize $\pm0.0024$} & {\scriptsize $\pm0.0014$} & {\scriptsize $\pm0.0011$} & {\scriptsize $\pm0.0007$} \\ \hline
\textit{Improve} & \textbf{+4.80\%} & \textbf{+8.23\%} & \textbf{+3.29\%} & \textbf{+5.50\%} & \textbf{+9.59\%} & \textbf{+9.87\%} & \textbf{+8.33\%} & \textbf{+8.71\%} & \textbf{+8.66\%} & \textbf{+10.91\%} & \textbf{+7.26\%} & \textbf{+8.81\%} \\ \hline
\end{tabular}%
}
\end{table*}

\subsection{\model Efficiency Analysis}\label{sec:efficiency}

\begin{wrapfigure}{r}{0.5\textwidth}
  \centering
  \includegraphics[width=\linewidth]{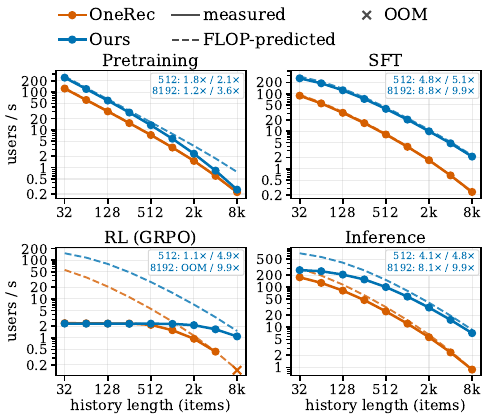}
  \caption{Throughput vs. history length. Solid lines denote measured values, while dashed lines show FLOP-based predictions. Inserted boxes report \model speedups (measured / predicted) at 512 and 8,192 items.}
  \label{fig:efficiency}
\end{wrapfigure}

We compare the throughput of \model against OneRec across pretraining (causal modeling), task-specific fine-tuning (last-item prediction), RL (GRPO), and inference on user interaction sequences on a single H200 with OneRec's batching recipe. End-to-end times covering OneRec's auxiliary text and reasoning data are in Appendix~\ref{app:e2e} for reference, as they are not directly comparable. While RecIF-Bench caps history at 512 items, industrial contexts scale far longer~\citep{hstu_meta_icml2024}; we therefore benchmark history lengths from $N = 32$ to $8{,}192$, concatenating real histories beyond 512 items. As shown in Figure~\ref{fig:efficiency}, \model's speedup widens with history length. We report both FLOP-predicted and measured throughput; \textit{note that theoretical FLOPs overlook runtime overheads such as memory bandwidth saturation (observed in pretraining) and kernel launch latencies (observed in RL)}. SFT and inference closely match FLOP predictions: \textbf{\model is $4.8\times$ faster in SFT and $4.1\times$ in inference at $N = 512$, reaching $8.8\times$ and $8.1\times$ at $N = 8{,}192$}. Pretraining gains stem from our compact 3-token SID format versus OneRec's 5-token representation (which adds begin/end delimiters); throughput should be the same under an idealized 3-token baseline for OneRec. For RL, fixed per-step overhead dominates up to $\sim 1\text{k}$ items, keeping throughput comparable; beyond this, \model shows a $2.2\times$ lead at $N = 2{,}048$ and $3.8\times$ at $N = 4{,}096$, before OneRec runs out of GPU memory at $N = 8{,}192$.

\subsection{Additional Experiments and Ablation Studies}\label{sec:exp_ablation}
\begin{wraptable}{r}{0.5\textwidth}
\centering
\vspace{-10pt}
\caption{HHP ablation on \model-1.7B (same init, pretrain, SFT, and GRPO, three seeds). Left: test
Recall@32 without (w/o) and with (w/) HHP; OneRec-1.7B included for reference. Right: share of test
targets (\%) whose first code, first two codes, or full SID occur among the user's history items.}
\label{tab:copy}
\small
\resizebox{0.5\columnwidth}{!}{%
\begin{tabular}{l ccc ccc}
\toprule
 & \multicolumn{3}{c}{Recall@32} & \multicolumn{3}{c}{In history (\%)} \\
\cmidrule(lr){2-4}\cmidrule(lr){5-7}
Task & OneRec & w/o & w/ & first & two & full \\
\midrule
Video       & 0.0272 & 0.0285          & \textbf{0.0364} & 41.1 & 8.5 & 7.3 \\
Product     & 0.0360 & 0.0375          & \textbf{0.0432} & 28.8 & 7.8 & 4.9 \\
Ad          & 0.0707 & 0.0782          & \textbf{0.0841} & 21.6 & 3.2 & 2.1 \\
Label-cond. & 0.0184 & 0.0263          & \textbf{0.0299} &  8.2 & 1.4 & 1.2 \\
\bottomrule
\end{tabular}
}
\end{wraptable}

\textbf{\model: HHP Effectiveness. }
We ablate the HHP on \model-1.7B. Both variants start from the same pretrained checkpoint and use identical SFT and GRPO; the only difference is whether HHP is added. Besides test Recall@32, Table~\ref{tab:copy} shows how much each target already appears in the user's history: the share of targets whose first code ($c_{t+1}^1$), first two codes ($c_{t+1}^1, c_{t+1}^2$), or full SID ($c_{t+1}^1, c_{t+1}^2, c_{t+1}^3$) matches some history item. The gains are largest where repeats are most common; the improvement on video is 28\% and less on others. We omit label prediction: its answer is a yes/no token, so the HHP plays no role there, and its AUC is unchanged within noise level (0.716 vs. 0.719).

\begin{wraptable}{r}{0.5\textwidth}
\centering
\vspace{-10pt}
\caption{Effect of initialization on \model-1.7B over 3 seeds. Recall@32/AUC reported. OneRec results provided for reference.}
\label{tab:grounding}
\small
\setlength{\tabcolsep}{5pt}
\resizebox{0.5\textwidth}{!}{%
\begin{tabular}{l cccc c}
\toprule
Initialization & Video & Product & Ad & Label-c. & Label-p. \\
\midrule
OneRec-1.7B (reference)  & 0.0272 & 0.0360 & 0.0707 & 0.0184 & 0.618 \\
\hline
Random               & 0.0285 & 0.0394 & 0.0771 & 0.0265 & 0.694 \\
Qwen3-1.7B-Base      & 0.0310 & 0.0396 & 0.0781 & 0.0289 & 0.704 \\
OneRec-1.7B-pretrain & \textbf{0.0364} & \textbf{0.0432} & \textbf{0.0841} & \textbf{0.0299} & \textbf{0.719} \\
\bottomrule
\end{tabular}
}
\end{wraptable}

\textbf{The Effect of Language Grounding.} \model's inputs and outputs contain no text, but its trunk can still start from a language model. We train the same \model-1.7B with an identical recipe (our pretraining, SFT and GRPO, same steps) from three initializations:
\emph{random}; \emph{Qwen3-1.7B-Base} (transformer layers only; SID embeddings start fresh); and \emph{OneRec-1.7B-pretrain} (both transformer and SID embeddings), the same Qwen3 model after OneRec's pretraining, which aligns SID tokens with item captions and co-trains on user histories, user profiles, general text, and recommendation reasoning traces, but includes no task-specific SFT yet. Table~\ref{tab:grounding} shows that language pretraining helps, and recommendation-grounded language pretraining helps much more. Qwen3-1.7B-Base improves video and label-conditioned Recall@32 by 9\% over random initialization and label-prediction AUC by 0.010. OneRec-1.7B-pretrain improves every task: Recall@32 by 28\% on video, 10\% on product, 9\% on ad and 13\% on label-conditioned recommendation, and AUC by 0.025.

\textbf{Scaling to 8B and Cold Start.} We additionally provide the results on scaling to 8B and cold-start items in Appendix~\ref{app:additional_exp}. In short, when scaled to 8B,  \model outperforms OneRec-8B, but by a smaller margin. We suspect that the gap narrows because OneRec gains more from language and reasoning data, and that reasoning-based recommenders may benefit further from scale; such models, however, are intensive to serve in industrial systems handling billions of requests per day. On cold-start items, \model outperforms pure-SID GR in Recall; while hard quantization can assign divergent codes to semantically adjacent items, our decoupled representation preserves continuous semantic proximity in the trunk while still transferring collaborative signals through shared SID prefixes at the head.

\section{Conclusion and Future Work}

In this work, we introduced \model, a framework that successfully bridges Seq-EBR and GR by decoupling continuous item sequence modeling from discrete SIDs. This fundamental decoupling eliminates the computational bottleneck of sequence inflation while preserving the benefits of ANN-free generative retrieval and exact cross-entropy supervision. By utilizing span-isolated attention and a hierarchical history pointer, \model achieves SOTA accuracy, an average 33.8\% improvement in Recall@32 on RecIF-Bench and 9.6\% in HR@10 on Amazon, while operating at over 4× the inference speed. 

For future work, we will focus on unifying our decoupled recommendation architecture with broad natural language modeling. While integrating and co-training on generalized language data offers a promising pathway for advanced reasoning and further improving recommendation fidelity, it is highly resource-demanding and remains out of scope for this current study; therefore, we will pursue this native language integration as our next dedicated research endeavor.

\clearpage
\newpage
\bibliographystyle{assets/plainnat}
\bibliography{paper}

@misc{OpenOneRec,
title={OpenOneRec Technical Report}, 
      author={Guorui Zhou and Honghui Bao and Jiaming Huang and Jiaxin Deng and Jinghao Zhang and Junda She and Kuo Cai and Lejian Ren and Lu Ren and Qiang Luo and Qianqian Wang and Qigen Hu and Rongzhou Zhang and Ruiming Tang and Shiyao Wang and Wuchao Li and Xiangyu Wu and Xinchen Luo and Xingmei Wang and Yifei Hu and Yunfan Wu and Zhanyu Liu and Zhiyang Zhang and Zixing Zhang and Bo Chen and Bin Wen and Chaoyi Ma and Chengru Song and Chenglong Chu and Defu Lian and Fan Yang and Feng Jiang and Hongtao Cheng and Huanjie Wang and Kun Gai and Pengfei Zheng and Qiang Wang and Rui Huang and Siyang Mao and Tingting Gao and Wei Yuan and Yan Wang and Yang Zhou and Yi Su and Zexuan Cheng and Zhixin Ling and Ziming Li},
      year={2025},
      eprint={2512.24762},
      archivePrefix={arXiv},
      primaryClass={cs.IR}
}

@article{onerec,
  title={Onerec: Unifying retrieve and rank with generative recommender and iterative preference alignment},
  author={Deng, Jiaxin and Wang, Shiyao and Cai, Kuo and Ren, Lejian and Hu, Qigen and Ding, Weifeng and Luo, Qiang and Zhou, Guorui},
  journal={arXiv preprint arXiv:2502.18965},
  year={2025}
}

@misc{onerec_think,
      title={OneRec-Think: In-Text Reasoning for Generative Recommendation}, 
      author={Zhanyu Liu and Shiyao Wang and Xingmei Wang and Rongzhou Zhang and Jiaxin Deng and Honghui Bao and Jinghao Zhang and Wuchao Li and Pengfei Zheng and Xiangyu Wu and Yifei Hu and Qigen Hu and Xinchen Luo and Lejian Ren and Zixing Zhang and Qianqian Wang and Kuo Cai and Yunfan Wu and Hongtao Cheng and Zexuan Cheng and Lu Ren and Huanjie Wang and Yi Su and Ruiming Tang and Kun Gai and Guorui Zhou},
      year={2025},
      eprint={2510.11639},
      archivePrefix={arXiv},
      primaryClass={cs.IR},
      url={https://arxiv.org/abs/2510.11639}, 
}

@article{tiger_google_neurips2023,
  title={Recommender systems with generative retrieval},
  author={Rajput, Shashank and Mehta, Nikhil and Singh, Anima and Hulikal Keshavan, Raghunandan and Vu, Trung and Heldt, Lukasz and Hong, Lichan and Tay, Yi and Tran, Vinh and Samost, Jonah and others},
  journal={Advances in Neural Information Processing Systems},
  volume={36},
  pages={10299--10315},
  year={2023}
}

@inproceedings{RLP_recsys2022,
  title={Recommendation as language processing (rlp): A unified pretrain, personalized prompt \& predict paradigm (p5)},
  author={Geng, Shijie and Liu, Shuchang and Fu, Zuohui and Ge, Yingqiang and Zhang, Yongfeng},
  booktitle={Proceedings of the 16th ACM conference on recommender systems},
  pages={299--315},
  year={2022}
}

@article{generative_retrieval_survey,
  title={From matching to generation: A survey on generative information retrieval},
  author={Li, Xiaoxi and Jin, Jiajie and Zhou, Yujia and Zhang, Yuyao and Zhang, Peitian and Zhu, Yutao and Dou, Zhicheng},
  journal={ACM Transactions on Information Systems},
  volume={43},
  number={3},
  pages={1--62},
  year={2025},
  publisher={ACM, New York, NY}
}

@article{LLM_retrieval_survey,
  title={Recommender systems in the era of large language models (llms)},
  author={Zhao, Zihuai and Fan, Wenqi and Li, Jiatong and Liu, Yunqing and Mei, Xiaowei and Wang, Yiqi and Wen, Zhen and Wang, Fei and Zhao, Xiangyu and Tang, Jiliang and others},
  journal={IEEE Transactions on Knowledge and Data Engineering},
  volume={36},
  number={11},
  pages={6889--6907},
  year={2024},
  publisher={IEEE}
}

@inproceedings{hstu_meta_icml2024,
    author = {Zhai, Jiaqi and Liao, Lucy and Liu, Xing and Wang, Yueming and Li, Rui and Cao, Xuan and Gao, Leon and Gong, Zhaojie and Gu, Fangda and He, Jiayuan and Lu, Yinghai and Shi, Yu},
    title = {Actions speak louder than words: trillion-parameter sequential transducers for generative recommendations},
    year = {2024},
    publisher = {JMLR.org},
    booktitle = {Proceedings of the 41st International Conference on Machine Learning},
    articleno = {2414},
    numpages = {26},
    location = {Vienna, Austria},
    series = {ICML'24}
    }

@inproceedings{lc_rec,
  title={Adapting large language models by integrating collaborative semantics for recommendation},
  author={Zheng, Bowen and Hou, Yupeng and Lu, Hongyu and Chen, Yu and Zhao, Wayne Xin and Chen, Ming and Wen, Ji-Rong},
  booktitle={2024 IEEE 40th International Conference on Data Engineering (ICDE)},
  pages={1435--1448},
  year={2024},
  organization={IEEE}
}

@inproceedings{SASRec_icdm2018,
  title={Self-attentive sequential recommendation},
  author={Kang, Wang-Cheng and McAuley, Julian},
  booktitle={2018 IEEE international conference on data mining (ICDM)},
  pages={197--206},
  year={2018},
  organization={IEEE}
}

@inproceedings{dsi_google_neurips2022,
 author = {Tay, Yi and Tran, Vinh and Dehghani, Mostafa and Ni, Jianmo and Bahri, Dara and Mehta, Harsh and Qin, Zhen and Hui, Kai and Zhao, Zhe and Gupta, Jai and Schuster, Tal and Cohen, William W and Metzler, Donald},
 booktitle = {Advances in Neural Information Processing Systems},
 doi = {10.52202/068431-1587},
 editor = {S. Koyejo and S. Mohamed and A. Agarwal and D. Belgrave and K. Cho and A. Oh},
 pages = {21831--21843},
 publisher = {Curran Associates, Inc.},
 title = {Transformer Memory as a Differentiable Search Index},
 volume = {35},
 year = {2022}
}

@inproceedings{RQVAE_CVPR2022,
  title={Autoregressive image generation using residual quantization},
  author={Lee, Doyup and Kim, Chiheon and Kim, Saehoon and Cho, Minsu and Han, Wook-Shin},
  booktitle={2022 IEEE/CVF conference on computer vision and pattern recognition (CVPR)},
  pages={11513--11522},
  year={2022},
  organization={IEEE}
}

@inproceedings{PLUM_google,
  title={Plum: Adapting pre-trained language models for industrial-scale generative recommendations},
  author={He, Ruining and Heldt, Lukasz and Hong, Lichan and Keshavan, Raghunandan and Mao, Shifan and Mehta, Nikhil and Su, Zhengyang and Tsai, Alicia and Wang, Yueqi and Wang, Shao-Chuan and others},
  booktitle={Proceedings of the ACM Web Conference 2026},
  pages={8093--8104},
  year={2026}
}

@inproceedings{amazon_reviews_dataset_2014,
  title={Image-based recommendations on styles and substitutes},
  author={McAuley, Julian and Targett, Christopher and Shi, Qinfeng and Van Den Hengel, Anton},
  booktitle={Proceedings of the 38th international ACM SIGIR conference on research and development in information retrieval},
  pages={43--52},
  year={2015}
}

@article{gru_rec,
  title={Session-based recommendations with recurrent neural networks},
  author={Hidasi, Bal{\'a}zs and Karatzoglou, Alexandros and Baltrunas, Linas and Tikk, Domonkos},
  journal={arXiv preprint arXiv:1511.06939},
  year={2015}
}

@inproceedings{NARM,
  title={Neural attentive session-based recommendation},
  author={Li, Jing and Ren, Pengjie and Chen, Zhumin and Ren, Zhaochun and Lian, Tao and Ma, Jun},
  booktitle={Proceedings of the 2017 ACM on Conference on Information and Knowledge Management},
  pages={1419--1428},
  year={2017}
}

@article{AttRec,
  title={Next item recommendation with self-attention},
  author={Zhang, Shuai and Tay, Yi and Yao, Lina and Sun, Aixin},
  journal={arXiv preprint arXiv:1808.06414},
  year={2018}
}

@inproceedings{bert4rec,
  title={BERT4Rec: Sequential recommendation with bidirectional encoder representations from transformer},
  author={Sun, Fei and Liu, Jun and Wu, Jian and Pei, Changhua and Lin, Xiao and Ou, Wenwu and Jiang, Peng},
  booktitle={Proceedings of the 28th ACM international conference on information and knowledge management},
  pages={1441--1450},
  year={2019}
}

@inproceedings{transformers4rec,
  title={Transformers4rec: Bridging the gap between nlp and sequential/session-based recommendation},
  author={de Souza Pereira Moreira, Gabriel and Rabhi, Sara and Lee, Jeong Min and Ak, Ronay and Oldridge, Even},
  booktitle={Proceedings of the 15th ACM conference on recommender systems},
  pages={143--153},
  year={2021}
}

@inproceedings{
GENRE,
title={Autoregressive Entity Retrieval},
author={Nicola De Cao and Gautier Izacard and Sebastian Riedel and Fabio Petroni},
booktitle={International Conference on Learning Representations},
year={2021},
url={https://openreview.net/forum?id=5k8F6UU39V}
}

@article{DSI,
  title={Transformer memory as a differentiable search index},
  author={Tay, Yi and Tran, Vinh and Dehghani, Mostafa and Ni, Jianmo and Bahri, Dara and Mehta, Harsh and Qin, Zhen and Hui, Kai and Zhao, Zhe and Gupta, Jai and others},
  journal={Advances in neural information processing systems},
  volume={35},
  pages={21831--21843},
  year={2022}
}

@article{NCI,
  title={A neural corpus indexer for document retrieval},
  author={Wang, Yujing and Hou, Yingyan and Wang, Haonan and Miao, Ziming and Wu, Shibin and Chen, Qi and Xia, Yuqing and Chi, Chengmin and Zhao, Guoshuai and Liu, Zheng and others},
  journal={Advances in Neural Information Processing Systems},
  volume={35},
  pages={25600--25614},
  year={2022}
}

@inproceedings{eager,
  title={Eager: Two-stream generative recommender with behavior-semantic collaboration},
  author={Wang, Ye and Xun, Jiahao and Hong, Minjie and Zhu, Jieming and Jin, Tao and Lin, Wang and Li, Haoyuan and Li, Linjun and Xia, Yan and Zhao, Zhou and others},
  booktitle={Proceedings of the 30th ACM SIGKDD Conference on Knowledge Discovery and Data Mining},
  pages={3245--3254},
  year={2024}
}

@misc{rearec,
      title={Think Before Recommend: Unleashing the Latent Reasoning Power for Sequential Recommendation}, 
      author={Jiakai Tang and Sunhao Dai and Teng Shi and Jun Xu and Xu Chen and Wen Chen and Jian Wu and Yuning Jiang},
      year={2025},
      eprint={2503.22675},
      archivePrefix={arXiv},
      primaryClass={cs.IR},
      url={https://arxiv.org/abs/2503.22675}, 
}

@article{mtgr,
  title={Mtgrboost: Boosting large-scale generative recommendation models in meituan},
  author={Wang, Yuxiang and Yan, Xiao and Ma, Chi and Huang, Mincong and Li, Xiaoguang and Yu, Lei and Liu, Chuan and Han, Ruidong and Jiang, He and Yin, Bin and others},
  journal={arXiv e-prints},
  pages={arXiv--2505},
  year={2025}
}

@inproceedings{onepiece,
  title={Onepiece: Bringing context engineering and reasoning to industrial cascade ranking system},
  author={Dai, Sunhao and Tang, Jiakai and Wu, Jiahua and Wang, Kun and Zhu, Yuxuan and Chen, Bingjun and Hong, Bangyang and Zhao, Yu and Fu, Cong and Wu, Kangle and others},
  booktitle={Proceedings of the 32nd ACM SIGKDD Conference on Knowledge Discovery and Data Mining V. 2},
  pages={7117--7128},
  year={2026}
}

@misc{GRLM,
      title={Unleashing the Native Recommendation Potential: LLM-Based Generative Recommendation via Structured Term Identifiers}, 
      author={Zhiyang Zhang and Junda She and Kuo Cai and Bo Chen and Shiyao Wang and Xinchen Luo and Qiang Luo and Ruiming Tang and Han Li and Kun Gai and Guorui Zhou},
      year={2026},
      eprint={2601.06798},
      archivePrefix={arXiv},
      primaryClass={cs.IR},
      url={https://arxiv.org/abs/2601.06798}, 
}

@article{qwen3embedding,
  title={Qwen3 Embedding: Advancing Text Embedding and Reranking Through Foundation Models},
  author={Zhang, Yanzhao and Li, Mingxin and Long, Dingkun and Zhang, Xin and Lin, Huan and Yang, Baosong and Xie, Pengjun and Yang, An and Liu, Dayiheng and Lin, Junyang and Huang, Fei and Zhou, Jingren},
  journal={arXiv preprint arXiv:2506.05176},
  year={2025}
}

@misc{qwen3technicalreport,
      title={Qwen3 Technical Report}, 
      author={An Yang and Anfeng Li and Baosong Yang and Beichen Zhang and Binyuan Hui and Bo Zheng and Bowen Yu and Chang Gao and Chengen Huang and Chenxu Lv and Chujie Zheng and Dayiheng Liu and Fan Zhou and Fei Huang and Feng Hu and Hao Ge and Haoran Wei and Huan Lin and Jialong Tang and Jian Yang and Jianhong Tu and Jianwei Zhang and Jianxin Yang and Jiaxi Yang and Jing Zhou and Jingren Zhou and Junyang Lin and Kai Dang and Keqin Bao and Kexin Yang and Le Yu and Lianghao Deng and Mei Li and Mingfeng Xue and Mingze Li and Pei Zhang and Peng Wang and Qin Zhu and Rui Men and Ruize Gao and Shixuan Liu and Shuang Luo and Tianhao Li and Tianyi Tang and Wenbiao Yin and Xingzhang Ren and Xinyu Wang and Xinyu Zhang and Xuancheng Ren and Yang Fan and Yang Su and Yichang Zhang and Yinger Zhang and Yu Wan and Yuqiong Liu and Zekun Wang and Zeyu Cui and Zhenru Zhang and Zhipeng Zhou and Zihan Qiu},
      year={2025},
      eprint={2505.09388},
      archivePrefix={arXiv},
      primaryClass={cs.CL},
      url={https://arxiv.org/abs/2505.09388}, 
}

@misc{minionerec,
      title={MiniOneRec: An Open-Source Framework for Scaling Generative Recommendation}, 
      author={Xiaoyu Kong and Leheng Sheng and Junfei Tan and Yuxin Chen and Jiancan Wu and An Zhang and Xiang Wang and Xiangnan He},
      year={2025},
      eprint={2510.24431},
      archivePrefix={arXiv},
      primaryClass={cs.IR},
      url={https://arxiv.org/abs/2510.24431}, 
}

@article{recsys_survey,
  title={A comprehensive survey on retrieval methods in recommender systems},
  author={Huang, Junjie and Chen, Jizheng and Lin, Jianghao and Qin, Jiarui and Feng, Ziming and Zhang, Weinan and Yu, Yong},
  journal={ACM Transactions on Information Systems},
  volume={44},
  number={1},
  pages={1--43},
  year={2025},
  publisher={ACM, New York, NY}
}

@inproceedings{recsys_items,
  title={Pixie: A system for recommending 3+ billion items to 200+ million users in real-time},
  author={Eksombatchai, Chantat and Jindal, Pranav and Liu, Jerry Zitao and Liu, Yuchen and Sharma, Rahul and Sugnet, Charles and Ulrich, Mark and Leskovec, Jure},
  booktitle={Proceedings of the 2018 world wide web conference},
  pages={1775--1784},
  year={2018}
}

\clearpage
\newpage
\beginappendix

\section{\model Training Details}\label{app:train_detail}

\subsection{RecIF-Bench}
\label{app:recif_details}

Table~\ref{tab:hparams} lists the hyperparameters of \model next to those of OneRec's released recipe; \model follows OneRec wherever the two pipelines share a stage.

\begin{table*}[h]
\centering
\small
\caption{Training hyperparameters on RecIF-Bench. OneRec hyperparameters are from their released recipe (scripts and configurations).}
\label{tab:hparams}
\begin{tabular}{lll}
\toprule
Hyperparameter & OneRec-1.7B & \model-1.7B \\
\midrule
\multicolumn{3}{l}{\emph{All stages}} \\
Optimizer & AdamW, $\epsilon{=}10^{-8}$ & AdamW, $\epsilon{=}10^{-8}$ \\
Weight decay & 0.1 & 0.1 \\
Gradient clipping & 1.0 & 1.0 \\
\midrule
\multicolumn{3}{l}{\emph{Pretraining (stage 1 / stage 2)}} \\
$\beta_1$, $\beta_2$ & 0.9, 0.95 & 0.9, 0.95 \\
Precision & bf16, fp32 master weights & bf16, fp32 master weights \\
Learning rate & $2{\times}10^{-4} \rightarrow 10^{-4}$, cosine & $2{\times}10^{-4} \rightarrow 10^{-4}$, cosine \\
\midrule
\multicolumn{3}{l}{\emph{SFT}} \\
$\beta_1$, $\beta_2$ & 0.9, 0.95 & 0.9, 0.95 \\
Learning rate & $2{\times}10^{-4} \rightarrow 10^{-4}$, cosine & $2{\times}10^{-4} \rightarrow 10^{-4}$, cosine \\
\midrule
\multicolumn{3}{l}{\emph{GRPO}} \\
$\beta_1$, $\beta_2$ & 0.9, 0.999 & 0.9, 0.999 \\
Learning rate & $2{\times}10^{-6}$, constant & $2{\times}10^{-6}$, constant \\
Prompts per step & 1 per GPU & 1 per GPU \\
Group size (beams) & 32 & 32 \\
KL coefficient & 0.001 & 0.001 \\
\midrule
\multicolumn{3}{l}{\emph{Evaluation}} \\
Beam size & 32 & 32 \\
\bottomrule
\end{tabular}
\end{table*}

\textbf{Data.} All training data are derived from OneRec's released RecIF-Bench training files, restricted to the recommendation tasks that can be expressed without language. Every natural-language template is replaced by a small set of task and field tokens (32 special tokens in total), and every item by its SID. Pretraining uses the 156,245 short-video interaction histories of OneRec's recommendation pretraining data. SFT mixes five tasks (short-video, ad, product and label-conditioned recommendation, and label prediction) in the proportions of OneRec's SFT mixture, with one pass over the short-video data (827,913 samples); the language-only tasks (interactive recommendation, item understanding and recommendation reasoning) are excluded. GRPO uses prompts from the four recommendation tasks, as in OneRec's RL data without its interactive task; 1, 000 prompts are held out for checkpoint selection, and the test sets are used only for the final evaluation.

\textbf{Model.}
\model uses the same Qwen3 architecture at 1.7B and 8B as OneRec. Its vocabulary holds the 3${\times}$8,192 SID codes and the 32 special tokens. Each history item enters as one token with its semantic embedding. SID codes are decoded by the trunk's output layer, restricted to the codes of each level. The HHP uses query and key dimension 256, a learned recency bias over distances up to 1,024 items, and one gate per SID level initialized at $\sigma(-2)$.

\textbf{Initialization.}
From OneRec-$\{$1.7B, 8B$\}$-pretrain we copy every transformer layer, the final norm, and the embedding and output rows of the SID codes, the SID markers and the padding and end-of-sequence tokens. The item projection $\mathbf{W}_\text{in}$, the task tokens and the HHP are initialized fresh. 

\textbf{Training.}
Pretraining has two stages, as in OneRec: stage~1 sees half of the histories and stage~2 all of them (1.5 passes),
and every position predicts the next SID code. SFT trains on the answer only, and adds the hierarchical history pointer. In GRPO, the policy beam-searches 32 SIDs per prompt; a beam's reward is 1 if its SID is one of the user's target items, as in OneRec. Advantages are normalized within the 32 beams, and the loss is the PPO-clip objective with a KL penalty to the SFT model (low-variance estimator). Every 1,000 steps we score the held-out prompts by Recall@32, keep the best checkpoint, and stop after 7 checks without improvement. Training sequences are packed into fixed-length rows with a FlexAttention mask that keeps samples separate. We train on one node of 8 H200 GPUs, with DDP at 1.7B and FSDP2 at 8B, using three seeds.

\textbf{Evaluation.}
We use OneRec's official benchmark code and test. For each test prompt, the model beam-searches 32 SIDs over
the full SID vocabulary, unconstrained as in OneRec, and the OneRec scorer maps SIDs to items and computes
Pass@$k$ and Recall@$k$ by item ID. For label prediction, the score is the probability of the positive answer token.

\subsection{Amazon}
\label{app:amazon_impl}

\textbf{Data and split.}
We use OneRec/GRLM's~\citep{GRLM, OpenOneRec}\footnote{OpenOneRec’s repository contains no code, checkpoints, or configs for Amazon datasets; they refer to GRLM for implementation; both papers report comparable Recall and NDCG. We therefore use GRLM's implementation.} processed Amazon Beauty, Sports, and Toys data and its protocol: each user's last 20 interactions are kept; the last item is the test target, the second-to-last the validation target, and the remaining interactions are used for training. Our test and validation targets and histories match GRLM's released implementation for every user, and metrics are computed with their evaluation script. 

\textbf{Item embeddings and SIDs.}
Each item's title, categories, and description are concatenated and encoded once with Qwen3-Embedding-4B; the embeddings are frozen. SIDs are built by RQ-KMeans: the embeddings are centered, L2-normalized, and reduced to 64 dimensions by PCA, then quantized by 3 levels of residual $k$-means with 256 codes each. At the last level, the items sharing a two-code prefix are assigned to distinct third-level centroids by Hungarian matching, so every item has a unique SID.

\textbf{Architecture.}
Each item's input vector is a LayerNorm and linear projection of its embedding (2,560$\to$384), followed by one residual MLP block (pre-LayerNorm, hidden size 1,536, GELU, zero-initialized output layer), plus a learned absolute position embedding. The history encoder is a 2-layer pre-norm causal Transformer (width 384, 6 heads, feed-forward size 1,536, GELU, dropout 0.3). The SID head is a 3-layer causal Transformer of the same type that decodes the three codes autoregressively from the encoder state; its softmax is restricted to codes that continue to an existing item. The hierarchical history pointer has two parts: a learned logit bias, indexed by level and recency, on the codes of history items that share the generated prefix, and a pointer over those items mixed into each level's distribution by a learned gate. A dense head scores an item by the cosine between a linear projection of the encoder state and the item's input vector, scaled by a learned temperature. The model has 11.5M trainable parameters and is trained from random initialization.

\textbf{Training.}
Every position of each user's training sequence predicts the next item. The loss is $\mathcal{L}=\mathcal{L}_{\text{gen}}+\lambda_1\,\mathcal{L}_{\text{dense}}+\lambda_2\,\mathcal{L}_{\text{align}}$, where $\lambda_1 =3, \lambda_2 = 0.3$, $\mathcal{L}_{\text{gen}}$ is the negative log-likelihood of the target's three codes (label smoothing 0.1), $\mathcal{L}_{\text{dense}}$ is an standard in-batch InfoNCE loss of the dense head in SeqEBR, with the batch's other distinct target items as negatives, and $\mathcal{L}_{\text{align}}$ predicts each batch item's own SID from its input vector as a regularizer. Whole history items are dropped from the input with probability 0.5 as prevent overfitting. We use AdamW (learning rate $10^{-3}$, weight decay 0.01, constant schedule), batches of 256 user sequences, gradient clipping at 1.0, and an exponential moving average of the weights (decay 0.999) for evaluation. After every epoch we compute validation HR@1 with beam search and keep the best checkpoint; training stops after 30 epochs without improvement.

\textbf{Inference.}
We run beam search over the three SID levels with beam size 50 following OneRec/GRLM, restricted to SIDs of existing items, and re-rank the 50 candidates by $\log p_{\text{SID}} + \beta \log p_{\text{dense}}$. The weight $\beta$ is chosen from $\{0, 0.25, 0.5, 1, 2, 4, 8\}$ by validation HR@1 (0.5 or 1.0 in all runs), and the top 20 items are returned.

\section{Additional Experiments and Results}\label{app:additional_exp}
\subsection{\model: Scaling to 8B}\label{app:scale8b}

We scale \model-1.7B to 8B again following the same backbone as OneRec. The results are shown in Table~\ref{tab:scale8b}. \model-8B outperforms OneRec-8B on 11 of 13 metrics. \model benefits less from scaling. From 1.7B to 8B, OneRec's Recall@32 rises by 31\% on video and product and 24\% on ad and label-conditioned recommendation, while \model's changes by +1\%, +6\%, +8\% and none, respectively. This is partially because the relatively small amount of interaction data does not use the full capacity of the backbone, while OneRec-8B co-trains with general knowledge, grounding, and reasoning data and unlocks the full capacity of these extra parameters. Reasoning-based recommenders may benefit even further from scale if we continue to scale up the model, reasoning data, and grounding data.

\begin{table*}[h!]
\centering
\caption{\model vs.\ OneRec at 1.7B and 8B on RecIF-Bench. OneRec results are taken from OpenOneRec~\citep{OpenOneRec}. Our results are reported as $\text{mean}_{\pm\text{std}}$ across 3 random seeds. \textbf{Bold} indicates the better of the two models at each size. \textit{Improve} denotes the relative improvement over OneRec at the same size.}
\label{tab:scale8b}
\resizebox{\textwidth}{!}{%
\begin{tabular}{l|ccc|ccc|ccc|ccc|c}
\hline
\multirow{2}{*}{\textbf{Method}} &
\multicolumn{3}{c|}{\textbf{Short Video Rec}} &
\multicolumn{3}{c|}{\textbf{Ad Rec}} &
\multicolumn{3}{c|}{\textbf{Product Rec}} &
\multicolumn{3}{c|}{\textbf{Label-Cond. Rec}} &
\multicolumn{1}{c}{\textbf{Label Pred.}} \\
& Pass@1 & Pass@32 & Recall@32 & Pass@1 & Pass@32 & Recall@32 & Pass@1 & Pass@32 & Recall@32 & Pass@1 & Pass@32 & Recall@32 & AUC \\
\hline
OneRec-1.7B & 0.0496 & 0.1710 & 0.0272 & 0.0169 & 0.2037 & 0.0707 & 0.0144 & 0.1571 & 0.0360 & 0.0064 & 0.0431 & 0.0184 & 0.6184 \\
\multirow{2}{*}{\textbf{\model-1.7B (Ours)}}
  & \textbf{0.0531} & \textbf{0.2250} & \textbf{0.0364} & \textbf{0.0203} & \textbf{0.2401} & \textbf{0.0841} & \textbf{0.0177} & \textbf{0.1843} & \textbf{0.0432} & \textbf{0.0119} & \textbf{0.0689} & \textbf{0.0299} & \textbf{0.7194} \\
  & {\scriptsize $\pm0.0015$} & {\scriptsize $\pm0.0088$} & {\scriptsize $\pm0.0015$} & {\scriptsize $\pm0.0006$} & {\scriptsize $\pm0.0014$} & {\scriptsize $\pm0.0008$} & {\scriptsize $\pm0.0012$} & {\scriptsize $\pm0.0023$} & {\scriptsize $\pm0.0011$} & {\scriptsize $\pm0.0002$} & {\scriptsize $\pm0.0024$} & {\scriptsize $\pm0.0012$} & {\scriptsize $\pm0.0011$} \\
\textit{Improve (1.7B)} & +7.06\% & +31.58\% & +33.82\% & +20.12\% & +17.87\% & +18.95\% & +22.92\% & +17.31\% & +20.00\% & +85.94\% & +59.86\% & +62.50\% & +16.33\% \\
\hline
OneRec-8B & 0.0542 & 0.2104 & 0.0355 & 0.0219 & 0.2490 & 0.0877 & 0.0187 & \textbf{0.1971} & \textbf{0.0470} & 0.0097 & 0.0535 & 0.0228 & 0.6615 \\
\multirow{2}{*}{\textbf{\model-8B (Ours)}}
  & \textbf{0.0562} & \textbf{0.2317} & \textbf{0.0368} & \textbf{0.0231} & \textbf{0.2553} & \textbf{0.0906} & \textbf{0.0189} & 0.1924 & 0.0460 & \textbf{0.0128} & \textbf{0.0684} & \textbf{0.0295} & \textbf{0.7224} \\
  & {\scriptsize $\pm0.0023$} & {\scriptsize $\pm0.0051$} & {\scriptsize $\pm0.0004$} & {\scriptsize $\pm0.0009$} & {\scriptsize $\pm0.0042$} & {\scriptsize $\pm0.0022$} & {\scriptsize $\pm0.0007$} & {\scriptsize $\pm0.0007$} & {\scriptsize $\pm0.0005$} & {\scriptsize $\pm0.0003$} & {\scriptsize $\pm0.0024$} & {\scriptsize $\pm0.0009$} & {\scriptsize $\pm0.0020$} \\
\textit{Improve (8B)} & +3.69\% & +10.12\% & +3.66\% & +5.48\% & +2.53\% & +3.31\% & +1.07\% & $-$2.38\% & $-$2.13\% & +31.96\% & +27.85\% & +29.39\% & +9.21\% \\
\hline
\end{tabular}%
}
\end{table*}

\subsection{Cold-Start Evaluation}
\label{app:cold_start}

\textbf{Setup.} We evaluate the RecIF-Bench models of the main comparison without retraining. The training split
consists of the 160,981 training users, who are disjoint from the test users. We count each item's training frequency as the number of training users who interacted with it in its domain (video, ad, or product), and define the cold item set as the items whose frequency is at or below the 5th percentile of this distribution. The 5th percentile is a single user in every domain, so the cold set covers 58\%, 39\% and
63\% of the training video, ad, and product items. We evaluate on the test samples with at least one cold target: 14,713 (37.9\% of test samples) for video, 5,799 (20.8\%) for product and 4,583 (13.1\%) for label-conditioned
recommendation. We omit ad because no model retrieves more than 2 of its 1,482 cold targets.

\textbf{Metrics.} Cold-R@$K$ is the benchmark's Recall@$K$ restricted to cold targets: for each evaluated sample, the fraction of its cold targets in the top $K$, averaged over samples.

\textbf{Results.} The results are provided in Table~\ref{tab:recif_cold_start}. Overall, cold items are so much harder for both models. However, \model still retrieves more cold targets than OneRec on all three tasks: its Cold-R@32 is 13\%, 115\% and 43\% higher on video, product, and label-conditioned recommendation, respectively. 

\begin{table*}[h]
\centering
\caption{Cold-start evaluation on RecIF-Bench. Cold-R@$K$ is Recall@$K$ over the test samples' cold targets
(items seen by a single training user, the 5th percentile of the training frequency distribution). We report the
mean over 3 seeds with $_{\pm\text{std}}$ included for \model. The better of the two is \textbf{bolded}. Overall, \model is better at all three tasks.}
\label{tab:recif_cold_start}
\resizebox{0.8\textwidth}{!}{%
\begin{tabular}{l|cc|cc|cc}
\hline
\multirow{2}{*}{\textbf{Method}} & \multicolumn{2}{c|}{\textbf{Video}} & \multicolumn{2}{c|}{\textbf{Product}} & \multicolumn{2}{c}{\textbf{Label-cond.}} \\
 & Cold-R@10 & Cold-R@32 & Cold-R@10 & Cold-R@32 & Cold-R@10 & Cold-R@32 \\ \hline
OneRec-1.7B & 0.0258 & 0.0303 & 0.0024 & 0.0040 & 0.0092 & 0.0099 \\
\multirow{2}{*}{\textbf{\model-1.7B (Ours)}}
            & \textbf{0.0279} & \textbf{0.0342} & \textbf{0.0038} & \textbf{0.0086} & \textbf{0.0116} & \textbf{0.0142} \\
            & {\scriptsize $\pm0.0007$} & {\scriptsize $\pm0.0020$} & {\scriptsize $\pm0.0005$} & {\scriptsize $\pm0.0003$} & {\scriptsize $\pm0.0001$} & {\scriptsize $\pm0.0008$} \\
\end{tabular}
}
\end{table*}

\subsection{Additional Information on \model Efficiency Analysis}
\subsubsection{Efficiency Analysis Details}\label{app:efficiency}
\textbf{Benchmark.} OneRec-1.7B's released weights are loaded into our Qwen3 implementation, so both models use the same kernels: FlexAttention for training, SDPA prefill for inference, and the same beam search.
Following the setup in OneRec~\citep{OpenOneRec}, each training step includes the AdamW update. Timings are medians of 5 steps after warm-up. For histories up to $N{=}512$, we real video test users' last $N$ items; beyond 512, the full 512-item histories of consecutive real users, concatenated. OneRec receives its benchmark prompt with the history's SID tokens replaced (5 per item); \model receives its compact dense item embedding sequence with the same items. FLOPs are computed analytically per user from the exact token counts and attention masks. A multiply-add counts as 2 FLOPs, training as $3\times$ the forward pass, and activation recomputation is excluded. The counts are verified to match PyTorch's \texttt{FlopCounterMode} exactly. Table~\ref{tab:efficiency} summarizes the cost per stage.

\begin{table*}[t]
\centering
\small
\caption{Per-user computational cost of \model-1.7B vs. OneRec-1.7B across history lengths $N$. 
$P$ denotes FLOPs per token in the transformer's linear layers, $d$ is the model dimension, $r=256$ is the HHP width, and $V, V'$ are the vocabulary sizes of OneRec and \model, respectively. Evaluation uses beam size $B=32$. Speedups report FLOP-predicted values, with measured speedups from real runs on a single NVIDIA H200 in parentheses; (--) indicates OneRec ran out of memory (OOM).}
\label{tab:efficiency}
\resizebox{1\textwidth}{!}{
\begin{tabular}{l cc cc cc cc}
\toprule
 & \multicolumn{2}{c}{Complexity per user} & \multicolumn{2}{c}{Trunk tokens} & \multicolumn{2}{c}{TFLOPs/user, $N{=}512$ / $8192$} & \multicolumn{2}{c}{Speedup} \\
\cmidrule(lr){2-3}\cmidrule(lr){4-5}\cmidrule(lr){6-7}\cmidrule(lr){8-9}
Stage & OneRec & \model & OneRec & \model & OneRec & \model & $N{=}512$ & $N{=}8192$ \\
\midrule
Pretraining & $O(5NP + 12.5N^2d + 5NdV)$ & $O(3NP + 1.5N^2d + 3NdV')$ & $5N$ & $3N$ & 29.5 / 1012 & 13.8 / 285 & 2.1$\times$ (1.8$\times$) & 3.6$\times$ (1.2$\times$) \\
SFT         & $O(5NP + 12.5N^2d)$        & $O(NP + 0.5N^2d + Nr)$      & $5N{+}92$ & $N{+}53$ & 25.0 / 927 & 4.9 / 94 & 5.1$\times$ (4.8$\times$) & 9.9$\times$ (8.8$\times$) \\
RL (GRPO)   & $O(5NP + 12.5N^2d + 5BNd)$ & $O(NP + 0.5N^2d + BN(d{+}r))$ & $5N{+}141$ & $N{+}101$ & 42.1 / 1547 & 8.6 / 156 & 4.9$\times$ (1.1$\times$) & N/A \\
Inference   & $O(5NP + 12.5N^2d + 5BNd)$ & $O(NP + 0.5N^2d + BN(d{+}r))$ & $5N{+}141$ & $N{+}101$ & 8.5 / 310 & 1.8 / 31 & 4.8$\times$ (4.1$\times$) & 9.9$\times$ (8.1$\times$) \\
\bottomrule
\end{tabular}
}
\end{table*}

\subsubsection{End-to-End Training Time} \label{app:e2e}
We timed every stage of OneRec-1.7B's released recipe in its own training code, with its released scripts and configurations, on one $8{\times}$H200 node, and extrapolated to the number of steps the recipe prescribes.
The data is built and tokenized with OneRec's own data pipeline. Pretraining uses 15.6M samples (11.3B tokens per epoch, 73\% general text) and SFT uses 17.6M samples (16.3B tokens, 69\% general text); both run for 4 epochs. On-policy distillation covers 200K general-domain prompts, and GRPO runs for 20 epochs over 958K prompts. For \model, wall-clock time is measured on the same node type; GRPO stops early, after 8K--10K steps. Table~\ref{tab:e2e} reports node-hours (GPU-hours$/8$). Measured using the step counts in its released checkpoints, OneRec takes 214 node-hours, of which 174 come after pretraining; GRPO dominates OneRec's cost because, per step, OneRec generates about 380 tokens of text before decoding items. \model takes 42 node-hours to train end-to-end, with 39.7 node-hours coming from using the pretrained weights from OneRec as initialization and only 2.4 node-hours spent after pretraining. Note that this is not a like-for-like comparison: OneRec also trains on general-domain text and reasoning data and distills general capabilities, all of which \model omits.

\begin{table}[h]
\centering
\small
\setlength{\tabcolsep}{6pt}
\caption{Training cost in $8{\times}$H200 node-hours. \emph{OneRec (estimated)} is estimated up to the step counts in the checkpoints that OneRec's scripts load.}
\label{tab:e2e}
\begin{tabular}{l rr}
\toprule
Stage & OneRec (estimated) & \model \\
\midrule
OneRec pretraining, stage 1 (shared) & 10.3 & 10.3 \\
OneRec pretraining, stage 2 (shared) & 29.4 & 29.4 \\
\model pretraining (warm up item embeddings)          & --   & 0.87 \\
SFT                         & 29.8 & 0.26 \\
On-policy distillation      & 37   & --   \\
GRPO                        & 107  & 1.24 \\
\midrule
Total                       & 214  & 42   \\
\bottomrule
\end{tabular}
\end{table}

\end{document}